\documentclass[letterpaper]{article} 
\usepackage[preprint]{aaai2027}  
\usepackage[hyphens]{url}  
\usepackage{graphicx} 
\usepackage{natbib}  
\usepackage{caption} 
\usepackage{booktabs}
\usepackage{amsmath}
\usepackage{amssymb}
\usepackage{multirow}

\title{SAFARI: Target-Adaptive Search over Functional Regions for Zero-Shot Object Navigation}
\author{
    Kaibo Jin\textsuperscript{\rm 1,\rm 2}\equalcontrib,
    Yun Pei\textsuperscript{\rm 3}\equalcontrib,
    Minghang Zhu\textsuperscript{\rm 1,\rm 2}\equalcontrib,
    Yuxin Guo\textsuperscript{\rm 1,\rm 2},\\
    Qibin Hu\textsuperscript{\rm 3},
    Minglin Chen\textsuperscript{\rm 3},
    Sheng Ao\textsuperscript{\rm 1,\rm 2}\corresponding
}
\affiliations{
    \textsuperscript{\rm 1}Fujian Key Laboratory of Urban Intelligent Sensing and Computing, Xiamen University, Xiamen, China\\
    \textsuperscript{\rm 2}Key Laboratory of Multimedia Trusted Perception and Efficient Computing, Ministry of Education of China, Xiamen University, Xiamen, China\\
    \textsuperscript{\rm 3}Sun Yat-sen University, China\\
    kaibooo@stu.xmu.edu.cn, aosh@xmu.edu.cn
}

\begin{document}

\maketitle

\begin{abstract}
Object-goal navigation (ObjectNav) requires an agent to find a target object in an unknown environment. Existing zero-shot methods primarily guide exploration toward unexplored areas, while viewpoint optimization is typically applied only after a target candidate has been detected. Consequently, a target requiring fine-grained observation can be missed even though its surrounding area has been traversed, and existing methods do not bring the search back to recover it. To address this limitation, we propose \textbf{SAFARI}, a zero-shot ObjectNav framework for target-adaptive search over functional regions. SAFARI incrementally groups nearby objects that support a shared function into functional regions, yielding a compact representation of local functional context. We further introduce a VLM-guided adaptive search policy with Region--Frontier Reasoning, which masks frontiers associated with regions where the target is unlikely to appear and selects objects in target-relevant regions for re-observation from a closer viewpoint. We evaluate SAFARI on HM3D-OVON, HM3D-v1, and HM3D-v2, where it achieves the highest SPL across all three benchmarks and the best or second-best SR among compared zero-shot methods. Ablation studies further validate the effectiveness of functional region construction and the complementary roles of frontier masking and object-guided re-observation.
\end{abstract}

\begin{links}
    \ifdefined\iflatexml
    \else
      \renewcommand{\link}[2]{\par\mbox{%
        \pdfstartlink attr{/Border [0 0 0]} user{/Subtype /Link /A << /S /URI /URI (#2) >>}%
        \textbf{#1} --- \url{#2}\pdfendlink}}%
    \fi
    \link{Project Page}{https://kaibooo.github.io/SAFARI/}
\end{links}

\section{Introduction}

\begin{figure}[t]
  \centering
  \includegraphics[width=\columnwidth]{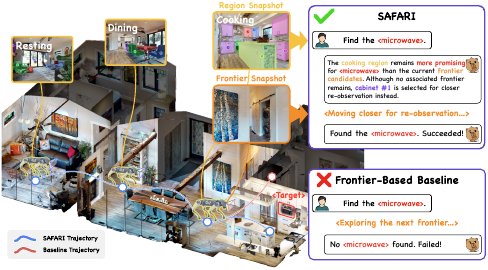}
  \caption{Motivation of SAFARI. A frontier-based baseline fails to detect a partially occluded microwave while traversing a cooking area and continues exploring other frontiers. SAFARI instead reasons over region and frontier snapshots to select a closer viewpoint in the cooking area, revealing the target.}
  \label{fig:teaser}
\end{figure}

Object-goal navigation (ObjectNav) aims to enable an embodied agent to locate an instance of a target category in an unseen environment, serving as a fundamental capability for household and service robots~\citep{objectnav}. Early learning-based approaches~\citep{semexp,poni} typically rely on task-specific training and are constrained by the object categories encountered during training. Recent zero-shot ObjectNav methods instead exploit the semantic and commonsense knowledge encoded in large language models (LLMs) and vision-language models (VLMs), enabling navigation toward open-vocabulary targets without additional task-specific supervision~\citep{esc,l3mvn,vlfm}.

Despite recent progress, existing zero-shot ObjectNav methods primarily formulate search as an exploration problem over unexplored space. Most approaches select among frontier regions, \textit{i.e.}, boundaries between explored and unexplored areas, to expand environmental coverage~\citep{esc,vlfm,apexnav}. Meanwhile, viewpoint optimization and active re-observation are typically introduced only after a target candidate has been detected, aiming to verify or approach the target~\citep{sgnav,strive,msgnav}. Such a paradigm implicitly assumes that once a region has been explored, it has been sufficiently observed for target recognition. However, this assumption is unreliable in realistic environments, where targets may be partially occluded, observed from suboptimal viewpoints, or require fine-grained visual evidence for recognition~\citep{apexnav}.

This limitation leads to a fundamental search inefficiency. As illustrated in Fig.~\ref{fig:teaser}, a frontier-based agent may traverse a target-relevant region, such as a kitchen, but fail to recognize a partially occluded microwave due to insufficient observation. Since existing methods only trigger verification after explicit target detection, the agent continues exploring new frontiers and cannot recover the missed target. Conversely, repeatedly revisiting all explored regions could improve recall but introduces substantial navigation overhead. Therefore, effective ObjectNav requires a mechanism to determine \textbf{where additional search effort should be allocated} and \textbf{when a closer observation of an explored region is preferable to further exploration}.

Humans naturally address this trade-off by reasoning about the functional context of places. For example, a microwave is more likely to appear in a cooking area than in a bedroom, and an already visited cooking area may still deserve additional inspection if the target has not been sufficiently observed. Inspired by this observation, we propose \textbf{SAFARI}, a zero-shot ObjectNav framework that performs target-adaptive search over functional regions.

Specifically, SAFARI first constructs a functional representation of the environment by incrementally grouping nearby objects that support a shared function into functional regions. These regions provide compact contextual information for estimating target relevance beyond individual object observations. Based on this representation, we introduce a VLM-guided adaptive search policy with Region--Frontier Reasoning, which jointly considers unexplored frontiers and previously observed regions. The policy can suppress exploration directions associated with target-irrelevant regions and select informative objects for closer re-observation in target-relevant regions. Unlike existing approaches that rely on target candidates to initiate viewpoint optimization, SAFARI enables selective re-observation as an explicit search decision before target detection. Furthermore, reasoning is performed only at sparse region-level decision points, avoiding frequent VLM queries during navigation.

We evaluate SAFARI on HM3D-OVON, HM3D-v1, and HM3D-v2. The results demonstrate that SAFARI achieves state-of-the-art zero-shot ObjectNav performance, obtaining the highest SPL across all three benchmarks and the best SR on HM3D-OVON and HM3D-v2. Extensive ablation studies further validate the effectiveness of functional regions and reveal the complementary roles of frontier masking and object-guided re-observation.

The contributions of this work are summarized as follows:
\begin{itemize}
\item We formulate zero-shot ObjectNav as a target-adaptive search problem that balances frontier exploration and selective re-observation, enabling recovery from missed targets before explicit target detection.
\item We introduce a functional region representation that captures contextual relationships among objects, together with a VLM-guided Region--Frontier Reasoning policy for adaptive search allocation.
\item We conduct extensive experiments on three HM3D benchmarks and demonstrate consistent improvements in both navigation efficiency and success rate, supported by comprehensive component analysis.
\end{itemize}

\section{Related Work}

\paragraph{Object Goal Navigation.}
Existing ObjectNav methods fall into two categories, end-to-end and modular approaches. End-to-end methods learn navigation policies with reinforcement or imitation learning~\citep{ddppo,pirlnav}, while modular methods decompose the task into mapping and planning components~\citep{semexp,poni}, but both rely on task-specific training. Zero-shot methods instead build on pre-trained vision and language models, removing this training requirement and extending ObjectNav to open-vocabulary goals. Early methods match observations against the target with pre-trained embeddings~\citep{zson,cow}, and later ones score frontiers with LLM-derived commonsense~\citep{l3mvn,esc} or vision-language value maps~\citep{vlfm,gamap,apexnav}. However, these methods concentrate the search on unexplored space, implicitly treating traversed areas as fully observed. SAFARI instead keeps previously explored regions as search candidates alongside frontiers.

\paragraph{Large Language Models for ObjectNav.}
With internet-scale pre-training, LLMs and VLMs have shown strong commonsense reasoning and are increasingly used to guide vision-and-language navigation~\citep{navgemini} and the search process in zero-shot ObjectNav. Since raw observations accumulate throughout navigation, recent methods transform them into structured scene representations for these models to reason over. SG-Nav and MSGNav prompt the model with 3D scene graphs~\citep{sgnav,msgnav}, CogNav tracks cognitive states over an online cognitive map~\citep{cognav}, GLMap stores instance- and region-level semantics in a multi-scale Gaussian-language map~\citep{glmap}, and FBN links objects and scenes through shared functions to score frontiers~\citep{fbn}. Another line of work verifies a target candidate after it is detected. SG-Nav accumulates the credibility of the candidate over multiple views~\citep{sgnav}, STRIVE re-verifies it at an optimal viewpoint computed along the approach path~\citep{strive}, and MSGNav selects a final viewpoint with clear visibility of the located target~\citep{msgnav}. ImagineNav instead selects among imagined views before detection~\citep{imaginenav}. However, when guiding search, these models are used primarily to select among unexplored areas, while closer observations of explored areas are considered only after a target candidate has been identified. Consequently, a target may remain undetected even after its surrounding area has been explored. SAFARI addresses this limitation with Region--Frontier Reasoning, letting a VLM choose between exploring a frontier and obtaining a closer observation in a target-relevant region, while masking frontiers associated with target-irrelevant regions.
\section{Method}
\label{sec:method}

\subsection{Task Definition}
\label{sec:task_definition}

In zero-shot ObjectNav, an agent is required to find an instance of a target category $c$ in an unknown environment. At each time step $t$, the agent receives a posed RGB-D observation consisting of an RGB image $I_t$, a depth map $D_t$, and the camera pose $P_t=\langle\mathbf{p}_t,\mathbf{R}_t\rangle$ of position $\mathbf{p}_t$ and orientation $\mathbf{R}_t$. Poses are provided by the simulator rather than estimated by registration or relocalization~\citep{spinnet,spinnet-tpami,buffer,leader}. The navigation policy predicts an action $a_t\in\mathcal{A}$. The action space $\mathcal{A}$ consists of \texttt{move\_forward}, \texttt{turn\_left}, \texttt{turn\_right}, \texttt{look\_up}, \texttt{look\_down}, and \texttt{stop}. An episode is considered successful if the agent issues \texttt{stop} within $d_s$ meters of a target instance before the step budget $T$ is exhausted.

\subsection{Overview}
\label{sec:overview}

\begin{figure*}[t]
    \centering
    \includegraphics[width=\textwidth]{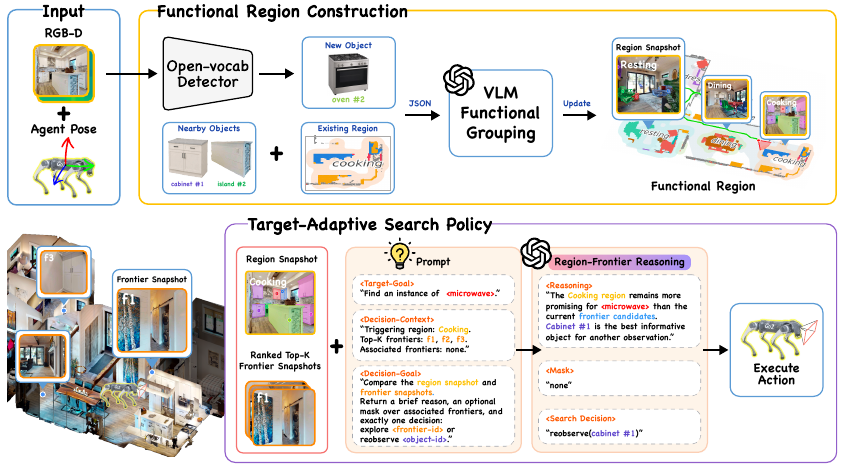}
    \caption{Overview of SAFARI. SAFARI incrementally constructs functional regions and combines region and frontier snapshots through Region--Frontier Reasoning to adapt frontier exploration and selective region re-observation.}
    \label{fig:pipeline}
\end{figure*}

Fig.~\ref{fig:pipeline} illustrates SAFARI, which comprises functional region construction and a target-adaptive search policy. Given posed RGB-D observations, SAFARI incrementally maintains persistent object instances and frontier candidates during navigation. It groups nearby objects that support a shared function into functional regions and summarizes each region with a region snapshot, providing compact functional context for search. In parallel, a vision-language value map scores and ranks frontier candidates, each represented by a frontier snapshot. Given the target category and both types of snapshots, the VLM-guided policy performs Region--Frontier Reasoning to consider frontier exploration together with selective region re-observation. Accordingly, it redirects the search through two mechanisms: temporarily masking frontiers associated with regions where the target is unlikely to appear, and selecting an object in a target-relevant region for re-observation from a closer viewpoint. We describe functional region construction in Section~\ref{sec:functional_region_construction} and the target-adaptive search policy in Section~\ref{sec:target_adaptive_search_policy}.

\subsection{Functional Region Construction}
\label{sec:functional_region_construction}

Because a missed target yields no detection to act on, deciding where to re-observe must rely on contextual cues from the surrounding objects. SAFARI therefore organizes nearby objects that support a shared function~\citep{fbn} into functional regions. We define a functional region as:
\begin{equation}
    r_k = (\mathcal{O}_k, \phi_k, o_k^{\mathrm{rep}}),
    \label{eq:functional_region}
\end{equation}
where \(\mathcal{O}_k\) is a set of objects, \(\phi_k\) is a functional label such as \emph{cooking} or \emph{sleeping} drawn from a controlled vocabulary \(\mathcal{C}_f\) of indoor functions, and \(o_k^{\mathrm{rep}}\in\mathcal{O}_k\cup\{\varnothing\}\) is an optional representative object, the one most indicative of the function. Each region is formed independently of the target, and each object belongs to at most one region.

\paragraph{Persistent Object Instances.}
For each RGB observation, we query an open-vocabulary segmentation model~\citep{sam3} with a controlled set of indoor object categories, and project each predicted mask into world coordinates using the depth map and camera pose. Observations of the same physical object across frames are then merged into one persistent object with a unique identifier. These persistent objects are the units that SAFARI groups into functional regions.

\paragraph{Functional Grouping.}
SAFARI groups objects into regions incrementally as they are observed. When a new object appears, SAFARI considers it together with the nearby objects reachable from it and the regions already formed around them, and asks a VLM which of these objects support a shared function. Based on this judgment, it returns one of four grouping operations \(\{\textit{join},\textit{form},\textit{merge},\textit{leave}\}\): (i)~\textit{join} adds the object to an existing region; (ii)~\textit{form} creates a new region under an inferred functional label; (iii)~\textit{merge} combines nearby regions that serve the same function; and (iv)~\textit{leave} keeps the object unassigned until more objects are seen nearby. For a new or updated region, it also names the representative object \(o_k^{\mathrm{rep}}\), or leaves it undefined when no object clearly stands out.

The objects of one place are seldom seen at once, so a region forms over several observations. SAFARI therefore marks a region as \emph{settled} once its objects remain unchanged for a fixed number of consecutive grouping updates, and exposes it to the search policy only once settled. A later object joining the region resets this status and defers reconsideration until it settles again.

\paragraph{Region Snapshot.}
Once a region has settled, SAFARI summarizes it with a region snapshot \(S_k\) for later visual reasoning. Inspired by 3D-Mem~\citep{threedmem}, SAFARI selects this image from the frames that have observed the region, choosing the one that shows the region best: the representative object, when defined, is clearly visible, and as many of the region's objects as possible appear together. For a sleeping region, for example, SAFARI favors a frame that shows the bed along with as many nearby objects as possible. On this frame, each visible object is marked with its identifier using Set-of-Mark prompting~\citep{som}, so that the snapshot presents the whole region at once and lets the VLM point to any object in it by index.

\subsection{Target-Adaptive Search Policy}
\label{sec:target_adaptive_search_policy}

Following VLFM~\citep{vlfm}, SAFARI ranks frontiers with a vision-language value map by target relevance and explores the highest-ranked one by default. Once the target is detected with sufficient confidence under ApexNav's target-centric semantic fusion~\citep{apexnav}, the agent switches to target approach and stops within the success distance \(d_s\). On top of this base policy, SAFARI lets the functional regions guide the search through Region--Frontier Reasoning. Each frontier is represented by a frontier snapshot and associated with the regions it shows (Frontier Snapshots). At a few region-level decision points, a VLM compares the triggering region with the current frontiers and either selects an unmasked frontier for exploration, optionally after masking a subset of the region's associated frontiers, or selects an object in the region for re-observation (Frontier Masking and Object-Guided Re-observation).

\paragraph{Frontier Snapshots.}
To make unexplored directions comparable with regions, SAFARI represents each active frontier \(f\) by a frontier snapshot \(S_f\), an image of the view toward \(f\)~\citep{threedmem}. We associate a region with a frontier according to what the snapshot shows: we denote by \(\mathcal{F}_{k,t}^{\mathrm{assoc}}\) the frontiers whose snapshots contain at least one object of \(r_k\). This visual association lets the region provide functional context for the frontier; it does not imply that the frontier lies within or leads to the region.

\paragraph{Region--Frontier Reasoning.}
SAFARI invokes Region--Frontier Reasoning at sparse region-level decision points. A decision point arises when a region settles, including when it settles again after its objects change, and when the last frontier associated with a region is explored or invalidated. This event-driven schedule avoids querying the VLM at every navigation step. For a triggering region \(r_k\), let \(\mathcal{K}_t\) denote the top-\(K\) frontiers under the value-map ranking. Given the target category \(c\), the region snapshot \(S_k\), the frontier snapshots \(\{S_f\}_{f\in\mathcal{K}_t}\), and the associated frontiers \(\mathcal{F}_{k,t}^{\mathrm{assoc}}\), the policy produces:
\begin{equation}
    d_t=(\mathcal{M}_t,u_t)=\Phi_{\mathrm{VLM}}\left(c,S_k,\{S_f\}_{f\in\mathcal{K}_t},\mathcal{F}_{k,t}^{\mathrm{assoc}}\right),
    \label{eq:region_frontier_reasoning}
\end{equation}
where \(\mathcal{M}_t\subseteq\mathcal{K}_t\cap\mathcal{F}_{k,t}^{\mathrm{assoc}}\) is a possibly empty mask set, and \(u_t\) specifies whether the agent next executes \(\textit{explore}(f)\) or \(\textit{reobserve}(o)\). If \(u_t=\textit{explore}(f)\), then \(f\in\mathcal{K}_t\setminus\mathcal{M}_t\), and any mask is applied before exploration. If \(u_t=\textit{reobserve}(o)\), then \(\mathcal{M}_t=\emptyset\), and \(o\in\mathcal{O}_k^{\mathrm{vis}}\) is an object visible in \(S_k\) that admits a reachable re-observation viewpoint and has not previously been re-observed for the current target.

\paragraph{Frontier Masking.}
The value map scores how promising a direction looks, but not what the place shown along that direction is used for. Frontiers associated with a region may therefore remain highly ranked because of the objects shown in their snapshots, even when the target is unlikely to appear in that region. To keep the search away from such directions, a nonempty mask set \(\mathcal{M}_t\) temporarily removes the selected frontiers from the candidate pool before \(u_t\) is executed, allowing the agent to explore another frontier. When the target is a microwave, for instance, frontiers associated with a sleeping region are masked, and the agent moves on toward more promising directions. A masked frontier is only deprioritized and is returned to the candidate pool once all unmasked reachable frontiers are exhausted.

\paragraph{Object-Guided Re-observation.}
A target seen only from afar may be missed by the detector, so an area already traversed may still contain the target. When a target-relevant region has yielded no detection, \(u_t=\textit{reobserve}(o)\) picks one of its visible objects \(o\) for a closer look. Because the region is compared with the current frontier candidates, SAFARI can select re-observation even while frontiers elsewhere remain active. Inspired by MSGNav~\citep{msgnav}, SAFARI selects a reachable viewpoint near \(o\) that faces it with a clear view. SAFARI navigates toward the selected viewpoint and switches to target approach upon a sufficiently confident target detection; otherwise, frontier exploration resumes after the re-observation. Because each re-observation costs a detour, SAFARI re-observes each object at most once per target.
\begin{table*}[!t]
\centering
\setlength{\tabcolsep}{5.0pt}
\begin{tabular}{llcccccc}
\toprule
\multirow{2}{*}{\textbf{Method}} & \multirow{2}{*}{\textbf{Venue}} &
\multicolumn{2}{c}{\textbf{HM3D-OVON}} & \multicolumn{2}{c}{\textbf{HM3D-v1}} & \multicolumn{2}{c}{\textbf{HM3D-v2}} \\
\cmidrule(lr){3-4} \cmidrule(lr){5-6} \cmidrule(lr){7-8}
& & SR$\uparrow$ & SPL$\uparrow$ & SR$\uparrow$ & SPL$\uparrow$ & SR$\uparrow$ & SPL$\uparrow$ \\
\midrule
ESC~\citep{esc} & ICML'23 & -- & -- & 39.2 & 22.3 & -- & -- \\
L3MVN~\citep{l3mvn} & IROS'23 & -- & -- & 50.4 & 23.1 & 36.3 & 15.7 \\
OpenFMNav~\citep{openfmnav} & NAACL-F'24 & -- & -- & 54.9 & 24.4 & -- & -- \\
VoroNav~\citep{voronav} & ICML'24 & -- & -- & 42.0 & 26.0 & -- & -- \\
VLFM~\citep{vlfm} & ICRA'24 & 35.2 & 19.6 & 52.5 & 30.4 & 63.6 & 32.5 \\
TriHelper~\citep{trihelper} & IROS'24 & -- & -- & 56.5 & 25.3 & -- & -- \\
InstructNav~\citep{instructnav} & CoRL'24 & -- & -- & -- & -- & 58.0 & 20.9 \\
SG-Nav~\citep{sgnav} & NeurIPS'24 & -- & -- & 54.0 & 24.9 & 49.6 & 25.5 \\
TANGO~\citep{tango} & CVPR'25 & 35.5 & 19.5 & -- & -- & -- & -- \\
ApexNav~\citep{apexnav} & RAL'25 & -- & -- & 59.6 & 33.0 & 76.2 & 38.0 \\
ApexNav$^\dagger$~\citep{apexnav} & RAL'25 & 37.6 & 17.2 & 60.9 & 33.9 & 78.1 & \underline{38.8} \\
CogNav~\citep{cognav} & ICCV'25 & -- & -- & \textbf{72.5} & 26.2 & -- & -- \\
FBN~\citep{fbn} & ICCV'25 & -- & -- & 58.8 & 31.2 & -- & -- \\
STRIVE~\citep{strive} & ICRA'26 & -- & -- & 62.9 & \underline{34.2} & \underline{79.6} & 38.7 \\
GLMap~\citep{glmap} & CVPR'26 & -- & -- & 62.7 & 33.7 & -- & -- \\
MSGNav~\citep{msgnav} & CVPR'26 & 48.3$^*$ & 27.0$^*$ & -- & -- & 74.1 & 33.4 \\
OpenFrontier~\citep{openfrontier} & RSS'26 & \underline{39.0} & \underline{20.1} & -- & -- & 77.3 & 35.6 \\
\midrule
\textbf{SAFARI (Ours)} & Ours & \textbf{56.8} & \textbf{31.8} & \underline{63.1} & \textbf{37.8} & \textbf{80.3} & \textbf{43.2} \\
\bottomrule
\end{tabular}
\caption{Comparison with state-of-the-art zero-shot ObjectNav methods. A dash denotes an unreported result, $^\dagger$ marks results reproduced by us under the same 1.0\,m success-distance setting as SAFARI, and others are quoted from prior work. $^*$ marks a Val Seen result excluded from ranking. Best and second-best results are shown in \textbf{bold} and \underline{underlined}, respectively.}
\label{tab:main}
\end{table*}

\begin{table*}[!t]
\centering
\begin{minipage}[t]{0.48\textwidth}
\centering
\setlength{\tabcolsep}{3.0pt}
\begin{tabular}[t]{lccc}
\toprule
\textbf{Variant} & SR$\uparrow$ & SPL$\uparrow$ & SoftSPL$\uparrow$ \\
\midrule
w/ proximity-based regions & 52.8 & 28.4 & 30.7 \\
w/o frontier masking & 54.4 & 25.7 & 27.8 \\
w/o object-guided re-observation & 52.1 & 27.2 & 30.4 \\
\midrule
\textbf{SAFARI} & \textbf{56.8} & \textbf{31.8} & \textbf{34.1} \\
\bottomrule
\end{tabular}
\caption{Ablation of functional region grouping and target-adaptive search mechanisms on HM3D-OVON. Each variant changes one factor while keeping all others fixed; proximity-based regions replace functional grouping without altering the search policy.}
\label{tab:ablation}
\end{minipage}
\hfill
\begin{minipage}[t]{0.48\textwidth}
\centering
\setlength{\tabcolsep}{3.0pt}
\begin{tabular}[t]{lcccc}
\toprule
\textbf{Variant} & SR$\uparrow$ & SPL$\uparrow$ & Steps$\downarrow$ & Calls$\downarrow$ \\
\midrule
Base policy & 50.6 & 23.1 & \textbf{122.7} & \textbf{24.3} \\
Exhaustive re-observation & 56.1 & 20.7 & 172.0 & 31.7 \\
\midrule
\textbf{SAFARI} & \textbf{58.9} & \textbf{27.2} & 127.0 & 31.5 \\
\bottomrule
\end{tabular}
\caption{Navigation performance and cost on 180 randomly selected HM3D-OVON episodes. Calls reports the mean total number of VLM calls per episode.}
\label{tab:cost}
\end{minipage}
\end{table*}

\section{Experiments}

\begin{figure*}[!t]
\centering
\includegraphics[width=\textwidth]{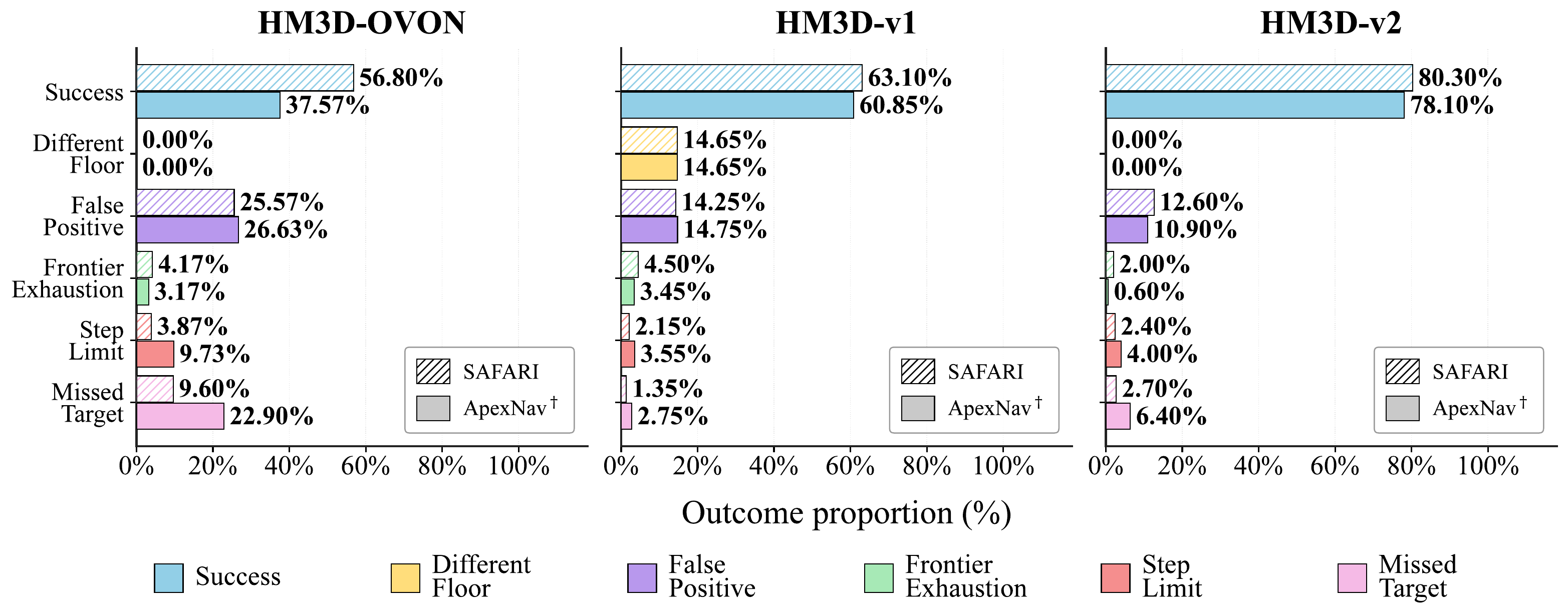}
\caption{Failure mode analysis. Episode-outcome distributions of SAFARI and ApexNav on HM3D-OVON, HM3D-v1, and HM3D-v2. Each episode is assigned to success or one of five mutually exclusive failure modes.}
\label{fig:failure_outcomes}
\end{figure*}

\subsection{Experimental Setup}

\noindent\textbf{Datasets:} We evaluate SAFARI in Habitat~\citep{savva2019habitat} on three benchmarks: 1) HM3D-OVON~\citep{ovon}, using its \textit{Val Unseen} split with 3{,}000 episodes across 36 scenes and 49 unseen goal categories; 2) HM3D-v1~\citep{ramakrishnan2021hm3d,habitatchallenge2022}, from the 2022 Habitat Challenge, with 2{,}000 episodes in 20 scenes and 6 goal categories; 3) HM3D-v2~\citep{yadav2023habitat,habitatchallenge2023}, from the 2023 Habitat Challenge, with 1{,}000 episodes in 36 scenes and the same 6 categories.

\noindent\textbf{Evaluation Metrics:} We evaluate performance using Success Rate (SR), the percentage of episodes in which the agent stops within the success distance of a target instance, and Success weighted by Path Length (SPL)~\citep{spl}, which further accounts for navigation efficiency by comparing the shortest and traveled path lengths. For the ablation study, we additionally report SoftSPL~\citep{softspl}, which replaces binary success in SPL with the agent's progress toward the target. Higher SR, SPL, and SoftSPL indicate better performance.

\noindent\textbf{Implementation Details:} In the Habitat setting, each episode allows up to 500 steps, and an episode succeeds when the agent stops within a 1.0\,m geodesic distance of a target instance. The agent receives 640$\times$480 RGB-D observations with a 79$^\circ$ horizontal field of view. Depth is limited to 5.0\,m, and the camera sits 0.88\,m above the floor. We use SAM3~\citep{sam3} for open-vocabulary object segmentation and BLIP-2~\citep{li2023blip} to construct the vision-language value map. We use Qwen3-VL-8B~\citep{qwen3vl} to perform both functional grouping over structured textual descriptions and Region--Frontier Reasoning over region and frontier snapshots.

\subsection{Main Results}

As shown in Tab.~\ref{tab:main}, SAFARI achieves an SR of 56.8\% and an SPL of 31.8\% on HM3D-OVON, outperforming OpenFrontier by 17.8 and 11.7 percentage points, respectively. On HM3D-v1, SAFARI achieves the highest SPL of 37.8\%, outperforming STRIVE by 3.6 percentage points, while its SR of 63.1\% ranks second to CogNav.
On HM3D-v2, SAFARI obtains the best SR and SPL of 80.3\% and 43.2\%, surpassing the strongest prior results by 0.7 percentage points in SR (STRIVE) and 4.4 percentage points in SPL (our reproduced ApexNav baseline).

\subsection{Ablation Study}

Tab.~\ref{tab:ablation} evaluates the functional region representation and the two mechanisms of the target-adaptive search policy on HM3D-OVON.

\noindent\textbf{Functional Region Representation.} Replacing functional regions with proximity-based regions lowers SR by 4.0 points and both SPL and SoftSPL by 3.4 points. Because both policy mechanisms operate on this shared representation, the consistent degradation indicates that functional grouping provides a stronger semantic basis for target-adaptive search than spatial proximity alone.

\noindent\textbf{Target-Adaptive Search Policy.} The two mechanisms affect complementary aspects of navigation. Removing object-guided re-observation produces the largest SR drop of 4.7 points, consistent with its role in recovering targets missed from the original viewpoint. Removing frontier masking instead produces the largest SPL and SoftSPL drops of 6.1 and 6.3 points, consistent with its role in avoiding inefficient exploration.

\subsection{Cost Analysis}

To analyze the navigation and reasoning costs of target-adaptive search, Tab.~\ref{tab:cost} compares SAFARI with two controlled variants. The base policy constructs functional regions but disables both frontier masking and object-guided re-observation, so the regions do not affect action selection. The exhaustive re-observation variant retains frontier masking but re-observes every settled region containing a valid object with a reachable re-observation viewpoint, with the VLM selecting the re-observation anchor. SAFARI instead selectively chooses between region re-observation and continued frontier exploration. Compared with the base policy, SAFARI improves both SR and SPL with only 4.3 additional steps. Despite nearly identical numbers of VLM calls (31.5 for SAFARI and 31.7 for exhaustive re-observation), SAFARI attains a 2.8-point higher SR and a 6.5-point higher SPL while requiring 45.0 fewer steps. Region--Frontier Reasoning accounts for only 7.2 of SAFARI's 31.5 calls per episode, equivalent to one call per 17.6 navigation steps, showing that it operates only at sparse region-level decision points.

\begin{figure*}[!t]
\centering
\includegraphics[width=\textwidth]{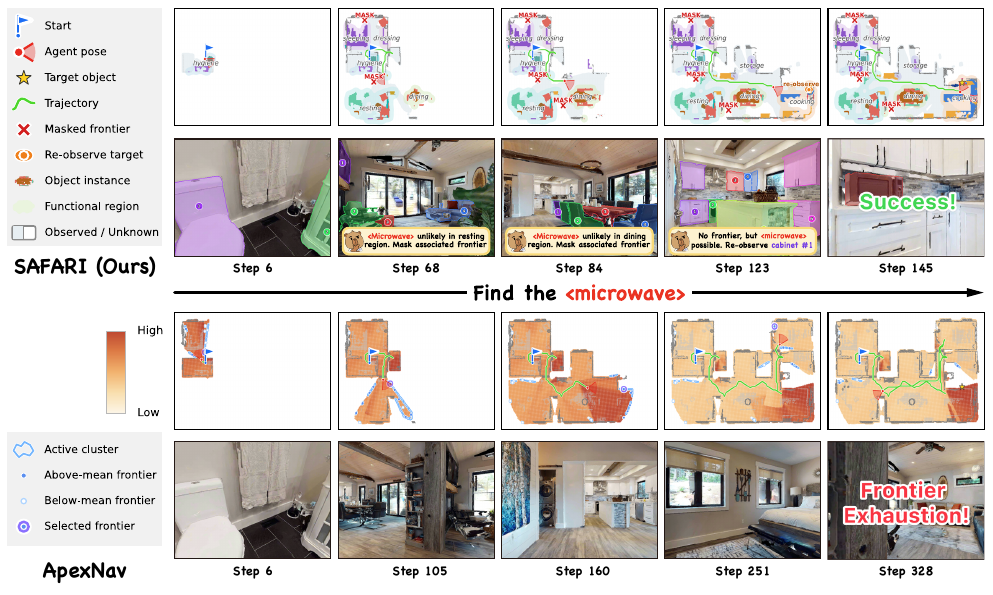}
\caption{Qualitative comparison between SAFARI and ApexNav when searching for a microwave from the same initial state. \textbf{Top:} SAFARI masks target-irrelevant frontiers and re-observes a cabinet in the cooking region, detecting the target and succeeding at Step~145. \textbf{Bottom:} ApexNav misses the target from a distant viewpoint and terminates after frontier exhaustion at Step~328.}
\label{fig:qualitative_results}
\end{figure*}

\subsection{Failure Mode Analysis}

Following the failure taxonomy of ApexNav~\citep{apexnav}, we assign each episode to one of six mutually exclusive outcomes based on its terminal state and minimum distance to a target instance: (1)~\emph{Success}, the agent reaches a target and issues a valid stop; (2)~\emph{Different Floor}, all target instances lie on a different floor from the starting position; (3)~\emph{False Positive}, the agent stops near an incorrectly detected object; (4)~\emph{Frontier Exhaustion}, no reachable frontier remains before the agent passes a target; (5)~\emph{Step Limit}, the action budget is exhausted before the agent passes a target; and (6)~\emph{Missed Target}, the agent passes within the 1.0\,m success distance of a target instance but fails to recognize it.

Fig.~\ref{fig:failure_outcomes} compares the episode-outcome distributions of SAFARI and our reproduced ApexNav baseline across the three benchmarks. On HM3D-OVON and HM3D-v2, the improvement in success is accompanied primarily by reductions in missed-target and step-limit failures. This pattern is consistent with object-guided re-observation recovering overlooked targets and frontier masking reducing exploration of less promising regions. On HM3D-v1, the overall shift is smaller, with different-floor and false-positive episodes accounting for most residual failures. False-positive rates remain similar on HM3D-OVON and HM3D-v1 while increasing slightly on HM3D-v2, and a focused analysis of the 180-episode HM3D-OVON subset in Tab.~\ref{tab:cost} further exposes this limitation: object-guided re-observation is triggered in 59 episodes and produces a prediction above the detector's acceptance threshold in 36; only 15 subsequently succeed, whereas 21 terminate with false-positive stops. Thus, re-observation can recover targets missed from the original viewpoint, but reliable target verification remains a major bottleneck.

\subsection{Qualitative Results}

Fig.~\ref{fig:qualitative_results} illustrates how frontier masking and object-guided re-observation act at different stages of the search. At Steps~68 and~84, the VLM determines that a microwave is unlikely to appear in the resting and dining regions and masks their associated frontiers. When no frontier associated with the cooking region remains at Step~123, Region--Frontier Reasoning nevertheless selects cabinet~\#1 in this target-relevant region for closer observation. While approaching the selected cabinet, SAFARI detects the microwave missed from the original viewpoint. In contrast, ApexNav continues frontier exploration after its distant missed detection and eventually exhausts all frontiers.
\section{Conclusion}

In this paper, we introduced SAFARI, a zero-shot ObjectNav framework for target-adaptive search that addresses missed-target failures by treating selective re-observation of previously observed functional regions as an explicit search option alongside frontier exploration. SAFARI incrementally groups nearby objects that support a shared function into functional regions, providing compact contextual cues for determining where the target is unlikely to appear and where a closer observation may recover a missed target. Using region and frontier snapshots, its VLM-guided Region--Frontier Reasoning policy compares these two classes of search candidates, masks frontiers associated with target-irrelevant regions, and selects objects in target-relevant regions as anchors for closer re-observation. Across HM3D-OVON, HM3D-v1, and HM3D-v2, SAFARI achieves the highest SPL among the compared zero-shot methods while maintaining competitive SR. Ablation studies further support the benefit of functional grouping and the complementary roles of frontier masking and object-guided re-observation. Failure analysis nevertheless shows that false-positive stops remain an important source of failure, suggesting that stronger target verification could further improve navigation reliability.

\section*{Acknowledgments}
This work was partially supported by the National Natural Science Foundation of China (No.~62501502), and the Fundamental Research Funds for the Central Universities (20720260165).

\bibliography{refs}

\begin{thebibliography}{43}
\providecommand{\natexlab}[1]{#1}

\bibitem[{Anderson et~al.(2018)Anderson, Chang, Chaplot, Dosovitskiy, Gupta,
  Koltun, Kosecka, Malik, Mottaghi, Savva, and Zamir}]{spl}
Anderson, P.; Chang, A.~X.; Chaplot, D.~S.; Dosovitskiy, A.; Gupta, S.; Koltun,
  V.; Kosecka, J.; Malik, J.; Mottaghi, R.; Savva, M.; and Zamir, A.~R. 2018.
\newblock {On Evaluation of Embodied Navigation Agents}.
\newblock arXiv:1807.06757.

\bibitem[{Ao et~al.(2023{\natexlab{a}})Ao, Guo, Hu, Yang, Markham, and
  Chen}]{spinnet-tpami}
Ao, S.; Guo, Y.; Hu, Q.; Yang, B.; Markham, A.; and Chen, Z.
  2023{\natexlab{a}}.
\newblock {You Only Train Once: Learning General and Distinctive 3D Local
  Descriptors}.
\newblock \emph{IEEE Transactions on Pattern Analysis and Machine
  Intelligence}, 45(3): 3949--3967.

\bibitem[{Ao et~al.(2023{\natexlab{b}})Ao, Hu, Wang, Xu, and Guo}]{buffer}
Ao, S.; Hu, Q.; Wang, H.; Xu, K.; and Guo, Y. 2023{\natexlab{b}}.
\newblock {BUFFER: Balancing Accuracy, Efficiency, and Generalizability in
  Point Cloud Registration}.
\newblock In \emph{Proceedings of the IEEE/CVF Conference on Computer Vision
  and Pattern Recognition (CVPR)}, 1255--1264.

\bibitem[{Ao et~al.(2021)Ao, Hu, Yang, Markham, and Guo}]{spinnet}
Ao, S.; Hu, Q.; Yang, B.; Markham, A.; and Guo, Y. 2021.
\newblock {SpinNet: Learning a General Surface Descriptor for 3D Point Cloud
  Registration}.
\newblock In \emph{Proceedings of the IEEE/CVF Conference on Computer Vision
  and Pattern Recognition (CVPR)}, 11753--11762.

\bibitem[{Bai et~al.(2025)Bai, Cai, Chen, Chen, Chen, Cheng, Deng, Ding, Gao,
  Ge, Ge, Guo, Huang, Huang, Huang, Hui, Jiang, Li, Li, Li, Li, Lin, Lin, Liu,
  Liu, Liu, Liu, Liu, Liu, Lu, Luo, Lv, Men, Meng, Ren, Ren, Song, Sun, Tang,
  Tu, Wan, Wang, Wang, Wang, Wang, Xie, Xu, Xu, Xu, Yang, Yang, Yang, Yang, Yu,
  Zhang, Zhang, Zhang, Zheng, Zhong, Zhou, Zhou, Zhou, Zhu, and Zhu}]{qwen3vl}
Bai, S.; Cai, Y.; Chen, R.; Chen, K.; Chen, X.; Cheng, Z.; Deng, L.; Ding, W.;
  Gao, C.; Ge, C.; Ge, W.; Guo, Z.; Huang, Q.; Huang, J.; Huang, F.; Hui, B.;
  Jiang, S.; Li, Z.; Li, M.; Li, M.; Li, K.; Lin, Z.; Lin, J.; Liu, X.; Liu,
  J.; Liu, C.; Liu, Y.; Liu, D.; Liu, S.; Lu, D.; Luo, R.; Lv, C.; Men, R.;
  Meng, L.; Ren, X.; Ren, X.; Song, S.; Sun, Y.; Tang, J.; Tu, J.; Wan, J.;
  Wang, P.; Wang, P.; Wang, Q.; Wang, Y.; Xie, T.; Xu, Y.; Xu, H.; Xu, J.;
  Yang, Z.; Yang, M.; Yang, J.; Yang, A.; Yu, B.; Zhang, F.; Zhang, H.; Zhang,
  X.; Zheng, B.; Zhong, H.; Zhou, J.; Zhou, F.; Zhou, J.; Zhu, Y.; and Zhu, K.
  2025.
\newblock {Qwen3-VL Technical Report}.
\newblock arXiv:2511.21631.

\bibitem[{Batra et~al.(2020)Batra, Gokaslan, Kembhavi, Maksymets, Mottaghi,
  Savva, Toshev, and Wijmans}]{objectnav}
Batra, D.; Gokaslan, A.; Kembhavi, A.; Maksymets, O.; Mottaghi, R.; Savva, M.;
  Toshev, A.; and Wijmans, E. 2020.
\newblock {ObjectNav Revisited: On Evaluation of Embodied Agents Navigating to
  Objects}.
\newblock arXiv:2006.13171.

\bibitem[{Cao et~al.(2025)Cao, Zhang, Yu, Liu, Qin, Zou, Du, and Xu}]{cognav}
Cao, Y.; Zhang, J.; Yu, Z.; Liu, S.; Qin, Z.; Zou, Q.; Du, B.; and Xu, K. 2025.
\newblock {CogNav: Cognitive Process Modeling for Object Goal Navigation with
  LLMs}.
\newblock In \emph{Proceedings of the IEEE/CVF International Conference on
  Computer Vision (ICCV)}, 9550--9560.

\bibitem[{Carion et~al.(2026)Carion, Gustafson, Hu, Debnath, Hu, {Suris
  Coll-Vinent}, Ryali, Alwala, Khedr, Huang, Lei, Ma, Guo, Kalla, Marks, Greer,
  Wang, Sun, R{\"a}dle, Afouras, Mavroudi, Xu, Wu, Zhou, Momeni, Hazra, Ding,
  Vaze, Porcher, Li, Li, Kamath, Cheng, Dollar, Ravi, Saenko, Zhang, and
  Feichtenhofer}]{sam3}
Carion, N.; Gustafson, L.; Hu, Y.-T.; Debnath, S.; Hu, R.; {Suris Coll-Vinent},
  D.; Ryali, C.; Alwala, K.~V.; Khedr, H.; Huang, A.; Lei, J.; Ma, T.; Guo, B.;
  Kalla, A.; Marks, M.; Greer, J.; Wang, M.; Sun, P.; R{\"a}dle, R.; Afouras,
  T.; Mavroudi, E.; Xu, K.; Wu, T.-H.; Zhou, Y.; Momeni, L.; Hazra, R.; Ding,
  S.; Vaze, S.; Porcher, F.; Li, F.; Li, S.; Kamath, A.; Cheng, H.~K.; Dollar,
  P.; Ravi, N.; Saenko, K.; Zhang, P.; and Feichtenhofer, C. 2026.
\newblock {SAM 3: Segment Anything with Concepts}.
\newblock In \emph{The Fourteenth International Conference on Learning
  Representations (ICLR)}.

\bibitem[{Chaplot et~al.(2020)Chaplot, Gandhi, Gupta, and
  Salakhutdinov}]{semexp}
Chaplot, D.~S.; Gandhi, D.~P.; Gupta, A.; and Salakhutdinov, R.~R. 2020.
\newblock {Object Goal Navigation using Goal-Oriented Semantic Exploration}.
\newblock In \emph{Advances in Neural Information Processing Systems},
  volume~33, 4247--4258.

\bibitem[{Datta et~al.(2021)Datta, Maksymets, Hoffman, Lee, Batra, and
  Parikh}]{softspl}
Datta, S.; Maksymets, O.; Hoffman, J.; Lee, S.; Batra, D.; and Parikh, D. 2021.
\newblock {Integrating Egocentric Localization for More Realistic Point-Goal
  Navigation Agents}.
\newblock In \emph{Proceedings of the Conference on Robot Learning (CoRL)},
  volume 155, 313--328. PMLR.

\bibitem[{Gadre et~al.(2023)Gadre, Wortsman, Ilharco, Schmidt, and Song}]{cow}
Gadre, S.~Y.; Wortsman, M.; Ilharco, G.; Schmidt, L.; and Song, S. 2023.
\newblock {CoWs on Pasture: Baselines and Benchmarks for Language-Driven
  Zero-Shot Object Navigation}.
\newblock In \emph{Proceedings of the IEEE/CVF Conference on Computer Vision
  and Pattern Recognition (CVPR)}, 23171--23181.

\bibitem[{Huang et~al.(2026)Huang, Zhao, Wang, Lu, Zhang, Qu, Li, Wang, and
  Wen}]{msgnav}
Huang, X.; Zhao, S.; Wang, Y.; Lu, X.; Zhang, W.; Qu, R.; Li, W.; Wang, Y.; and
  Wen, C. 2026.
\newblock {MSGNav: Unleashing the Power of Multi-modal 3D Scene Graph for
  Zero-Shot Embodied Navigation}.
\newblock In \emph{Proceedings of the IEEE/CVF Conference on Computer Vision
  and Pattern Recognition (CVPR)}, 37154--37163.

\bibitem[{Kuang, Lin, and Jiang(2024)}]{openfmnav}
Kuang, Y.; Lin, H.; and Jiang, M. 2024.
\newblock {OpenFMNav: Towards Open-Set Zero-Shot Object Navigation via
  Vision-Language Foundation Models}.
\newblock In \emph{Findings of the Association for Computational Linguistics:
  NAACL 2024}, 338--351. Association for Computational Linguistics.

\bibitem[{Li et~al.(2023)Li, Li, Savarese, and Hoi}]{li2023blip}
Li, J.; Li, D.; Savarese, S.; and Hoi, S. 2023.
\newblock {BLIP-2: Bootstrapping Language-Image Pre-training with Frozen Image
  Encoders and Large Language Models}.
\newblock In \emph{Proceedings of the 40th International Conference on Machine
  Learning}, volume 202, 19730--19742. PMLR.

\bibitem[{Long et~al.(2025)Long, Cai, Wang, Zhan, and Dong}]{instructnav}
Long, Y.; Cai, W.; Wang, H.; Zhan, G.; and Dong, H. 2025.
\newblock {InstructNav: Zero-shot System for Generic Instruction Navigation in
  Unexplored Environment}.
\newblock In \emph{Proceedings of The 8th Conference on Robot Learning}, volume
  270, 2049--2060. PMLR.

\bibitem[{Majumdar et~al.(2022)Majumdar, Aggarwal, Devnani, Hoffman, and
  Batra}]{zson}
Majumdar, A.; Aggarwal, G.; Devnani, B.; Hoffman, J.; and Batra, D. 2022.
\newblock ZSON: Zero-Shot Object-Goal Navigation using Multimodal Goal
  Embeddings.
\newblock In \emph{{Advances in Neural Information Processing Systems}},
  volume~35, 32340--32352.

\bibitem[{{Padilla Cerdio} et~al.(2026){Padilla Cerdio}, Sun, Pollefeys, and
  Blum}]{openfrontier}
{Padilla Cerdio}, E.; Sun, B.; Pollefeys, M.; and Blum, H. 2026.
\newblock {OpenFrontier: General Navigation with Visual-Language Grounded
  Frontiers}.
\newblock In \emph{Proceedings of Robotics: Science and Systems (RSS)}.

\bibitem[{Ramakrishnan et~al.(2022)Ramakrishnan, Chaplot, Al-Halah, Malik, and
  Grauman}]{poni}
Ramakrishnan, S.~K.; Chaplot, D.~S.; Al-Halah, Z.; Malik, J.; and Grauman, K.
  2022.
\newblock {PONI: Potential Functions for ObjectGoal Navigation With
  Interaction-Free Learning}.
\newblock In \emph{Proceedings of the IEEE/CVF Conference on Computer Vision
  and Pattern Recognition (CVPR)}, 18890--18900.

\bibitem[{Ramakrishnan et~al.(2021)Ramakrishnan, Gokaslan, Wijmans, Maksymets,
  Clegg, Turner, Undersander, Galuba, Westbury, Chang, Savva, Zhao, and
  Batra}]{ramakrishnan2021hm3d}
Ramakrishnan, S.~K.; Gokaslan, A.; Wijmans, E.; Maksymets, O.; Clegg, A.;
  Turner, J.; Undersander, E.; Galuba, W.; Westbury, A.; Chang, A.; Savva, M.;
  Zhao, Y.; and Batra, D. 2021.
\newblock {Habitat-Matterport 3D Dataset (HM3D): 1000 Large-scale 3D
  Environments for Embodied AI}.
\newblock In \emph{Proceedings of the Neural Information Processing Systems
  Track on Datasets and Benchmarks}, volume~1.

\bibitem[{Ramrakhya et~al.(2023)Ramrakhya, Batra, Wijmans, and Das}]{pirlnav}
Ramrakhya, R.; Batra, D.; Wijmans, E.; and Das, A. 2023.
\newblock {PIRLNav: Pretraining With Imitation and RL Finetuning for
  ObjectNav}.
\newblock In \emph{Proceedings of the IEEE/CVF Conference on Computer Vision
  and Pattern Recognition (CVPR)}, 17896--17906.

\bibitem[{Savva et~al.(2019)Savva, Kadian, Maksymets, Zhao, Wijmans, Jain,
  Straub, Liu, Koltun, Malik, Parikh, and Batra}]{savva2019habitat}
Savva, M.; Kadian, A.; Maksymets, O.; Zhao, Y.; Wijmans, E.; Jain, B.; Straub,
  J.; Liu, J.; Koltun, V.; Malik, J.; Parikh, D.; and Batra, D. 2019.
\newblock {Habitat: A Platform for Embodied AI Research}.
\newblock In \emph{Proceedings of the IEEE/CVF International Conference on
  Computer Vision (ICCV)}, 9338--9346.

\bibitem[{Wijmans et~al.(2020)Wijmans, Kadian, Morcos, Lee, Essa, Parikh,
  Savva, and Batra}]{ddppo}
Wijmans, E.; Kadian, A.; Morcos, A.; Lee, S.; Essa, I.; Parikh, D.; Savva, M.;
  and Batra, D. 2020.
\newblock {DD-PPO: Learning Near-Perfect PointGoal Navigators from 2.5 Billion
  Frames}.
\newblock In \emph{The Eighth International Conference on Learning
  Representations (ICLR)}.

\bibitem[{Wu et~al.(2026)Wu, Zhu, Liu, Li, Ao, Shen, Wen, and Wang}]{leader}
Wu, J.; Zhu, M.; Liu, D.; Li, W.; Ao, S.; Shen, S.; Wen, C.; and Wang, C. 2026.
\newblock {LEADER: Learning Reliable Local-to-Global Correspondences for LiDAR
  Relocalization}.
\newblock In \emph{Proceedings of the IEEE/CVF Conference on Computer Vision
  and Pattern Recognition (CVPR)}, 9932--9942.

\bibitem[{Wu et~al.(2024)Wu, Mu, Wu, Hou, Ma, Zhang, and Liu}]{voronav}
Wu, P.; Mu, Y.; Wu, B.; Hou, Y.; Ma, J.; Zhang, S.; and Liu, C. 2024.
\newblock {VoroNav: Voronoi-based Zero-shot Object Navigation with Large
  Language Model}.
\newblock In \emph{Proceedings of the 41st International Conference on Machine
  Learning}, volume 235, 53757--53775. PMLR.

\bibitem[{Yadav et~al.(2023{\natexlab{a}})Yadav, Krantz, Ramrakhya,
  Ramakrishnan, Yang, Wang, Turner, Gokaslan, Berges, Mottaghi, Maksymets,
  Chang, Savva, Clegg, Chaplot, and Batra}]{habitatchallenge2023}
Yadav, K.; Krantz, J.; Ramrakhya, R.; Ramakrishnan, S.~K.; Yang, J.; Wang, A.;
  Turner, J.; Gokaslan, A.; Berges, V.-P.; Mottaghi, R.; Maksymets, O.; Chang,
  A.~X.; Savva, M.; Clegg, A.; Chaplot, D.~S.; and Batra, D.
  2023{\natexlab{a}}.
\newblock {Habitat Challenge 2023}.
\newblock \url{https://aihabitat.org/challenge/2023/}.

\bibitem[{Yadav et~al.(2022)Yadav, Ramakrishnan, Turner, Gokaslan, Maksymets,
  Jain, Ramrakhya, Chang, Clegg, Savva, Undersander, Chaplot, and
  Batra}]{habitatchallenge2022}
Yadav, K.; Ramakrishnan, S.~K.; Turner, J.; Gokaslan, A.; Maksymets, O.; Jain,
  R.; Ramrakhya, R.; Chang, A.~X.; Clegg, A.; Savva, M.; Undersander, E.;
  Chaplot, D.~S.; and Batra, D. 2022.
\newblock {Habitat Challenge 2022}.
\newblock \url{https://aihabitat.org/challenge/2022/}.

\bibitem[{Yadav et~al.(2023{\natexlab{b}})Yadav, Ramrakhya, Ramakrishnan,
  Gervet, Turner, Gokaslan, Maestre, Chang, Batra, Savva, Clegg, and
  Chaplot}]{yadav2023habitat}
Yadav, K.; Ramrakhya, R.; Ramakrishnan, S.~K.; Gervet, T.; Turner, J.;
  Gokaslan, A.; Maestre, N.; Chang, A.~X.; Batra, D.; Savva, M.; Clegg, A.~W.;
  and Chaplot, D.~S. 2023{\natexlab{b}}.
\newblock {Habitat-Matterport 3D Semantics Dataset}.
\newblock In \emph{Proceedings of the IEEE/CVF Conference on Computer Vision
  and Pattern Recognition (CVPR)}, 4927--4936.

\bibitem[{Yang et~al.(2023)Yang, Zhang, Li, Zou, Li, and Gao}]{som}
Yang, J.; Zhang, H.; Li, F.; Zou, X.; Li, C.; and Gao, J. 2023.
\newblock {Set-of-Mark Prompting Unleashes Extraordinary Visual Grounding in
  GPT-4V}.
\newblock arXiv:2310.11441.

\bibitem[{Yang et~al.(2025)Yang, Yang, Zhou, Chen, Zhang, Du, and
  Gan}]{threedmem}
Yang, Y.; Yang, H.; Zhou, J.; Chen, P.; Zhang, H.; Du, Y.; and Gan, C. 2025.
\newblock {3D-Mem: 3D Scene Memory for Embodied Exploration and Reasoning}.
\newblock In \emph{Proceedings of the IEEE/CVF Conference on Computer Vision
  and Pattern Recognition (CVPR)}, 17294--17303.

\bibitem[{Yin et~al.(2024)Yin, Xu, Wu, Zhou, and Lu}]{sgnav}
Yin, H.; Xu, X.; Wu, Z.; Zhou, J.; and Lu, J. 2024.
\newblock SG-Nav: Online 3D Scene Graph Prompting for LLM-based Zero-shot
  Object Navigation.
\newblock In \emph{{Advances in Neural Information Processing Systems}},
  volume~37, 5285--5307.

\bibitem[{Yokoyama et~al.(2024{\natexlab{a}})Yokoyama, Ha, Batra, Wang, and
  Bucher}]{vlfm}
Yokoyama, N.; Ha, S.; Batra, D.; Wang, J.; and Bucher, B. 2024{\natexlab{a}}.
\newblock {VLFM: Vision-Language Frontier Maps for Zero-Shot Semantic
  Navigation}.
\newblock In \emph{2024 IEEE International Conference on Robotics and
  Automation (ICRA)}, 42--48.

\bibitem[{Yokoyama et~al.(2024{\natexlab{b}})Yokoyama, Ramrakhya, Das, Batra,
  and Ha}]{ovon}
Yokoyama, N.; Ramrakhya, R.; Das, A.; Batra, D.; and Ha, S. 2024{\natexlab{b}}.
\newblock {HM3D-OVON: A Dataset and Benchmark for Open-Vocabulary Object Goal
  Navigation}.
\newblock In \emph{2024 IEEE/RSJ International Conference on Intelligent Robots
  and Systems (IROS)}, 5543--5550.

\bibitem[{Yu, Kasaei, and Cao(2023)}]{l3mvn}
Yu, B.; Kasaei, H.; and Cao, M. 2023.
\newblock {L3MVN: Leveraging Large Language Models for Visual Target
  Navigation}.
\newblock In \emph{2023 IEEE/RSJ International Conference on Intelligent Robots
  and Systems (IROS)}, 3554--3560.

\bibitem[{Yuan et~al.(2024)Yuan, Huang, Hao, Wen, Tzes, and Fang}]{gamap}
Yuan, S.; Huang, H.; Hao, Y.; Wen, C.; Tzes, A.; and Fang, Y. 2024.
\newblock {GAMap: Zero-Shot Object Goal Navigation with Multi-Scale
  Geometric-Affordance Guidance}.
\newblock In \emph{Advances in Neural Information Processing Systems},
  volume~37, 39386--39408.

\bibitem[{Zhang et~al.(2024)Zhang, Zhang, Wang, Xiao, Jiang, Chen, and
  Xu}]{trihelper}
Zhang, L.; Zhang, Q.; Wang, H.; Xiao, E.; Jiang, Z.; Chen, H.; and Xu, R. 2024.
\newblock {TriHelper: Zero-Shot Object Navigation with Dynamic Assistance}.
\newblock In \emph{2024 IEEE/RSJ International Conference on Intelligent Robots
  and Systems (IROS)}, 10035--10042.

\bibitem[{Zhang et~al.(2025{\natexlab{a}})Zhang, Du, Wu, Zhou, Qi, Ma, and
  Zhou}]{apexnav}
Zhang, M.; Du, Y.; Wu, C.; Zhou, J.; Qi, Z.; Ma, J.; and Zhou, B.
  2025{\natexlab{a}}.
\newblock {ApexNAV: An Adaptive Exploration Strategy for Zero-Shot Object
  Navigation With Target-Centric Semantic Fusion}.
\newblock \emph{IEEE Robotics and Automation Letters}, 10(11): 11530--11537.

\bibitem[{Zhang et~al.(2026)Zhang, Wang, Song, Zhang, Xu, and Jiang}]{glmap}
Zhang, S.; Wang, Y.; Song, X.; Zhang, K.; Xu, Z.; and Jiang, S. 2026.
\newblock {Multi-Scale Gaussian-Language Map for Zero-shot Embodied Navigation
  and Reasoning}.
\newblock In \emph{Proceedings of the IEEE/CVF Conference on Computer Vision
  and Pattern Recognition (CVPR)}, 37086--37097.

\bibitem[{Zhang et~al.(2025{\natexlab{b}})Zhang, Yu, Song, Wang, and
  Jiang}]{fbn}
Zhang, S.; Yu, X.; Song, X.; Wang, Y.; and Jiang, S. 2025{\natexlab{b}}.
\newblock {Function-centric Bayesian Network for Zero-Shot Object Goal
  Navigation}.
\newblock In \emph{Proceedings of the IEEE/CVF International Conference on
  Computer Vision (ICCV)}, 19535--19545.

\bibitem[{Zhao, Li, and Yu(2026)}]{navgemini}
Zhao, G.; Li, G.; and Yu, Y. 2026.
\newblock {NavGemini: A Multi-Modal LLM Agent for Vision-and-Language
  Navigation}.
\newblock \emph{Visual Intelligence}, 4(1): 1.

\bibitem[{Zhao et~al.(2025)Zhao, Cai, Tang, and Wang}]{imaginenav}
Zhao, X.; Cai, W.; Tang, L.; and Wang, T. 2025.
\newblock {ImagineNav: Prompting Vision-Language Models as Embodied Navigator
  through Scene Imagination}.
\newblock In \emph{The Thirteenth International Conference on Learning
  Representations (ICLR)}.

\bibitem[{Zhou et~al.(2023)Zhou, Zheng, Pryor, Shen, Jin, Getoor, and
  Wang}]{esc}
Zhou, K.; Zheng, K.; Pryor, C.; Shen, Y.; Jin, H.; Getoor, L.; and Wang, X.~E.
  2023.
\newblock {ESC: Exploration with Soft Commonsense Constraints for Zero-shot
  Object Navigation}.
\newblock In \emph{Proceedings of the 40th International Conference on Machine
  Learning}, volume 202, 42829--42842. PMLR.

\bibitem[{Zhu et~al.(2026)Zhu, Li, Liu, Wang, Zhang, Francis, and Oh}]{strive}
Zhu, H.; Li, Z.; Liu, Z.; Wang, W.; Zhang, J.; Francis, J.; and Oh, J. 2026.
\newblock {STRIVE: Structured Representation Integrating VLM Reasoning for
  Efficient Object Navigation}.
\newblock In \emph{2026 IEEE International Conference on Robotics and
  Automation (ICRA)}, 21452--21459.

\bibitem[{Ziliotto et~al.(2025)Ziliotto, Campari, Serafini, and Ballan}]{tango}
Ziliotto, F.; Campari, T.; Serafini, L.; and Ballan, L. 2025.
\newblock {TANGO: Training-free Embodied AI Agents for Open-world Tasks}.
\newblock In \emph{Proceedings of the IEEE/CVF Conference on Computer Vision
  and Pattern Recognition (CVPR)}, 24603--24613.

\end{thebibliography}

\end{document}